\documentclass{article}
\PassOptionsToPackage{numbers}{natbib}
\usepackage[dblblindworkshop, final]{neurips_2026}
\workshoptitle{ML4Molecules: Agentic Systems for Molecular Sciences}
\usepackage[utf8]{inputenc} 
\usepackage[T1]{fontenc}    
\usepackage{url}            
\usepackage{booktabs}       
\usepackage{amsfonts}       
\usepackage{nicefrac}       
\usepackage{microtype}      
\usepackage{xcolor}         
\usepackage{graphicx}
\usepackage{float}
\usepackage{amsmath}
\usepackage[colorlinks=true,linkcolor=blue!60!black,citecolor=blue!60!black,urlcolor=blue!60!black]{hyperref}

\title{The Knowledge-Context Protocol for Chemistry}

\author{%
  Matthew Hart$^{1,2}$ \\
  \And
  Th\'eo A. Neukomm$^{1}$ \\
  \And
  Philippe Schwaller$^{1,2}$\\
  \\
  $^1$ Laboratory of Artificial Chemical Intelligence (LIAC), EPFL\\
 $^2$ National Centre of Competence in Research (NCCR) Separations\\
Correspondence to: matthew.hart@epfl.ch
}

\begin{document}

\maketitle
\begin{abstract}
Large language models are increasingly applied to diverse scientific tasks, but their performance degrades on knowledge outside their training data, and they rarely provide verifiable proof for their assertions. While retrieval-augmented generation supplies missing knowledge, it often returns disconnected text and offers little guarantee that a retrieved fact was actually used. We present the Knowledge-Context Protocol (KCP), a Model Context Protocol-based format that packages an ontology as a callable cartridge paired with search, query, and reasoning tools. This framework allows for assertions to be tracked and verified at inference time. We further pair KCP with automated natural language benchmark construction from the information in the ontologies. We evaluate nine open-weight and frontier models on 440 chemistry questions on acid base conjugation and reaction classification. When evaluated on QA accuracy, access to the KCP cartridge shows clear improvement over the tested baselines. Tool use analysis shows that correct answers are predominantly those reaching the required ontological entities. While the KCP is only applied to chemistry in this case, we position it as a route to grounded, locally-deployable domain expertise for large language models. 
\end{abstract}

\section{Introduction} \label{intro}
Large Language Models (LLMs) have been widely recognized for their potential in accelerating everyday workflows, literature compilation, and scientific discovery \cite{zhang-etal-2024-comprehensive-survey}. The effectiveness of LLMs in aiding in accelerating scientific workflows has been shown in the domains of physics, chemistry, materials science, biology, and  computer science \cite{zheng2025automation,m2024augmenting}. However, there are common limitations that occur across these domains. One is that performance is known to degrade when a given task falls outside the data distribution seen in training \cite{hendrycks2021unsolved}, often producing answers that are reasonable but incorrect rather than choosing not to answer \cite{huang2025survey,mirza2025framework}. Another is that scientific use of LLMs requires that a model's answers must be traceable and grounded, in a way that is interpretable to a domain expert; this is a problem with which many systems struggle \cite{lewis2020retrieval}. There is then a clear need for these systems to both supply knowledge that a model may lack and provide provenance for their stated facts \cite{lewis2020retrieval,huang2025survey}.

Expanding the scientific knowledge available to an LLM can be approached in several ways \cite{gao2023retrieval}. The most direct is to retrain the model on the missing knowledge through post-training. While effective, this is costly, must be repeated continually as knowledge grows or changes, and the retrained models remain prone to hallucination as an inherent feature of their architecture, no matter how reliable they become. These problems have motivated knowledge-injection techniques such as retrieval-augmented generation (RAG) or graph RAG \cite{lewis2020retrieval,edge2024local}. These supply knowledge at inference time rather than baking it into weights. These methods have proven effective in cases where the knowledge is contained in a retrievable document \cite{lewis2020retrieval}, but prove less effective when models are required to chain together disconnected information to answer a question \cite{tang2024multihop,liu2024lost}. Furthermore, in complicated scenarios, retrieval offers little guarantee that a returned passage was actually used, so grounding cannot be easily distinguished from a lucky guess.

The LLM used in these systems also acts as a constraint in scientific and industrial settings. The strongest general-purpose LLMs are closed source and only accessible through API endpoints, so their use requires sending data to a third party, and reliance on the same. Open-weight models can be run locally, but typically lag on specialized domain knowledge, which represents a gap an external knowledge source could close.

Ontologies offer a structured, machine-readable representation of domain knowledge that, despite several studies having been conducted \cite{bran2025ontology,gajderowicz2025rag}, remains underexplored for knowledge injection relative to the methods above. Their explicit entities, relations, and axioms make them a natural source of grounded facts. Prior efforts \cite{bran2025ontology} let LLMs draw on ontological knowledge, with integration typically being domain-specific. Much of the combined potential of LLMs and ontologies is therefore underexplored.

We present the Knowledge-Context Protocol (KCP), a standardized, Model Context Protocol \cite{anthropic2024mcp} (MCP)–based format that enables principled interaction between LLMs and ontologies. The ontology is exposed as a callable resource the model uses to make grounded, factual statements, rather than as unstructured text chunks being dumped in context. As a second contribution, we pair KCP with an automated benchmark construction system derived from the axioms and rules within the ontology itself, enabling fair knowledge evaluation that does not require the tested model to have access to the ontology, given it has knowledge about the subject. This preliminary work indicates that standardized ontology–LLM interaction and automated benchmarking together allow new knowledge to be integrated into open-source LLMs instantly with on-demand, verifiable knowledge grounding.

\section{Methods} \label{methods}

\subsection{KCP Construction}
The KCP is intended to be a standardized protocol for LLM interaction with semantic technologies. KCP includes cartridges, which are knowledge representations consisting of a directory containing a manifest that details namespaces, declared vocabulary, and reasoning profile. Also included is an ontology TBox for the knowledge schema, and an ABox detailing the instance-level information \cite{baader2007description}. Cartridges are produced via a python builder that computes a seed closure \cite{grau2008modular} over the source ontology. This also validates and canonicalizes chemical entities with RDKit and runs an OWL consistency check \cite{w3c2009owl}. At run time, cartridges are loaded into an in-memory Oxigraph quad store \cite{oxigraph}. The LLMs integrate with the cartridges through a series of tools via an MCP server, allowing the LLM to retrieve and reason over entities in the ontology. Section \ref{appendix} contains a complete list of tools available to the LLMs.

\begin{figure}[h]
    \centering
    \includegraphics[width=0.9\linewidth]{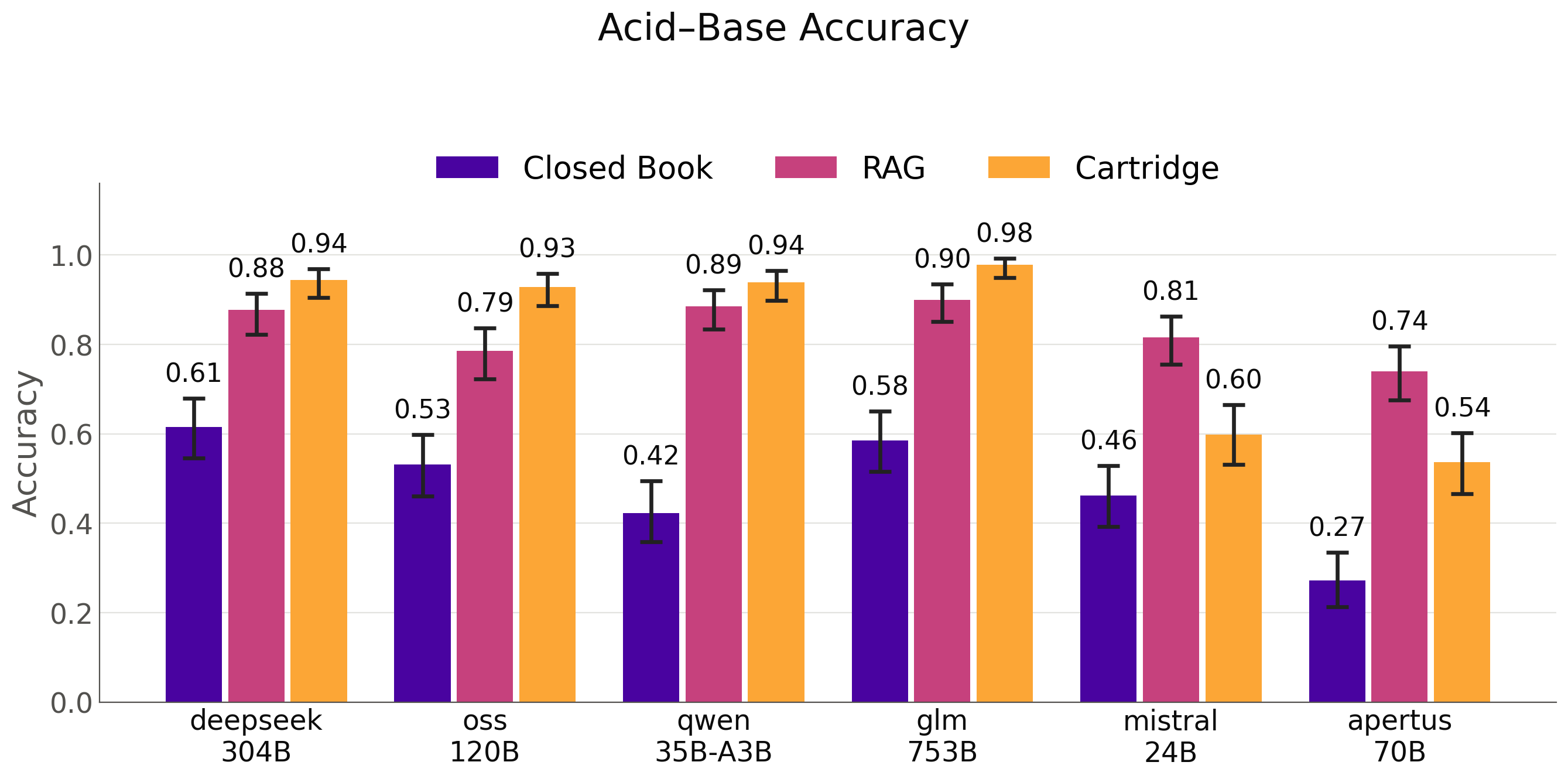}
    \caption{\textbf{Access to the cartridge improves acid-base question answering accuracy.} Open source models are able to utilize the KCP cartridge, with the greatest benefit to GLM, increasing from 58\% to 98\% accuracy. Error bars are 95\% confidence intervals.}
    \label{fig:AcidBaseQA}
\end{figure}
\begin{figure}[ht]
    \centering
    \includegraphics[width=0.9\linewidth]{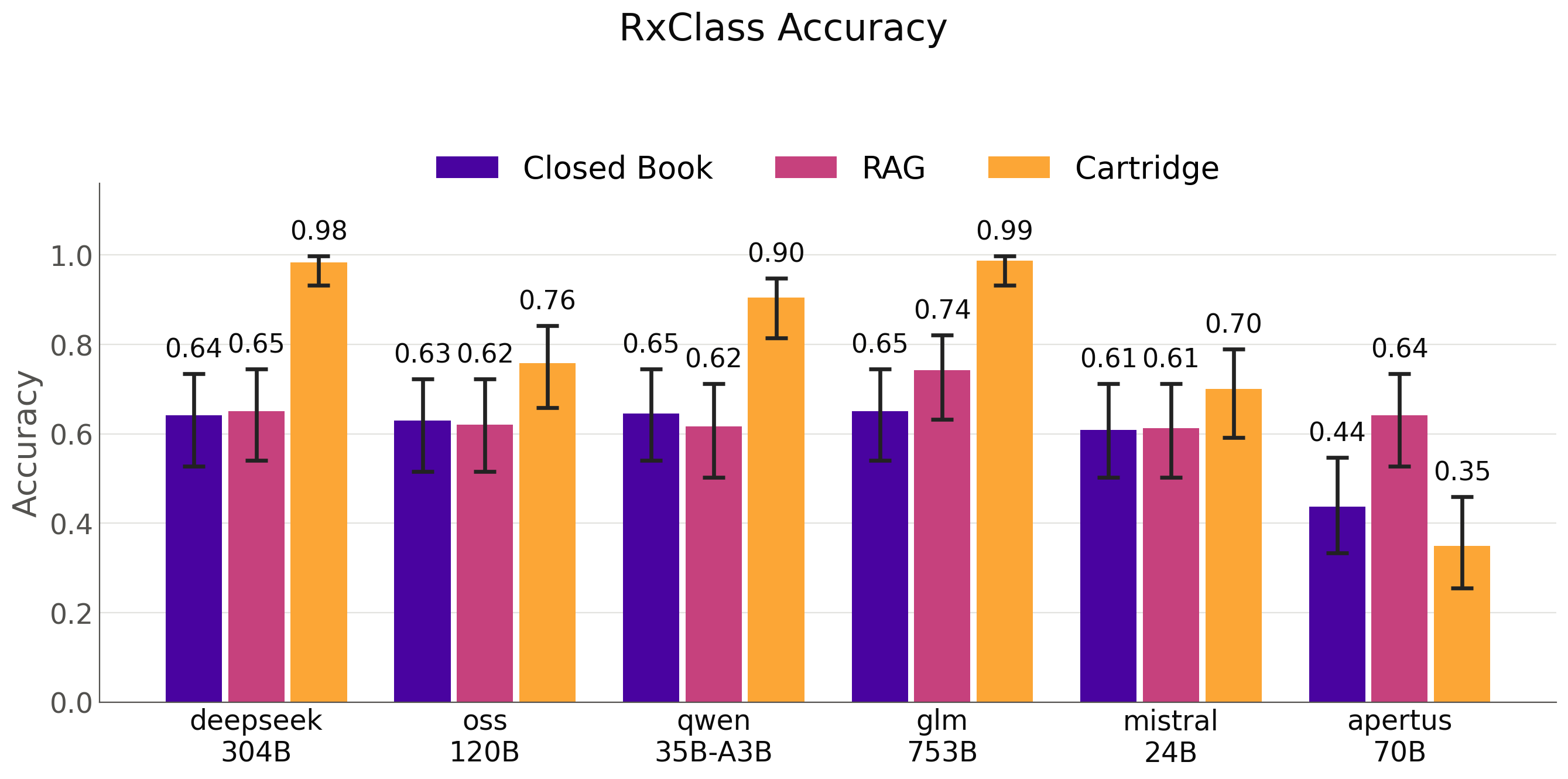}
    \caption{\textbf{KCP cartridge improves accuracy on single-hop reaction questions.} The larger reaction ontology proves more difficult to navigate for the RAG baseline. Error bars are 95\% confidence intervals.}
    \label{fig:RxClass1hop}
\end{figure}
\subsection{Ontology Selection and Benchmark Construction}
Two ontologies were selected for experiments. For acid–base chemistry, we utilized a reduced form of the ChEBI ontology \cite{degtyarenko2007chebi}, containing chemical entities and their conjugate acid/base relationships, along with their IUPAC synonyms and canonical SMILES, totaling 53 complete entities. For reaction chemistry we utilized the reaction classification ontology from ReactionClassifier (RxClass) \cite{armstrong2026agentic}, containing $\sim$ 14,000 classes of organic reactions arranged in a taxonomic hierarchy of increasingly granular SMIRKS templates.
Benchmarks are derived from the same ontologies that are used as the cartridges, allowing Internationalized Resource Identifier (IRI) \cite{duerst2005rfc} references to be easily verified. Semantic triples in the ontologies were used to construct natural language questions. For example, the semantic triple (acetic acid, has\textunderscore conjugate\textunderscore base, acetate) is easily turned into the question: "What is the conjugate base of acetic acid?". Since the edges {\it has\textunderscore conjugate\textunderscore base} and {\it has\textunderscore conjugate\textunderscore acid} are opposite, one-to-one bijective relations, we can equally as easily create the question: "What is the conjugate acid of acetate?". In order to construct multi-hop questions (questions which require multiple reasoning steps), the ReactionClassifier ontology was used in this same way to transform multi hop graph queries such as ("Arylboronic Acid + N-Heterocycle" is\textunderscore a "N-arylation with Arylboronic Acids" is\textunderscore a "N-arylation with Ar-X") into questions such as "Is the reaction 'Arylboronic Acid + N-Heterocycle' a kind of N-arylation with Ar-X?". The evaluation benchmarks consist of 200 acid-base questions, 240 reaction questions, 80 for each hop number. To address potential concerns about fairness of questions for LLMs without access to the cartridge, we ensure that there are no references to the ontologies or KCP in the question itself, making the questions purely about chemistry. See Section~\ref{appendix} for more details on how we constructed the ontologically grounded QA dataset.

\subsection{Evaluation and Experiments}

We evaluate six open-weight models and three closed source frontier models. DeepSeek-V4-Flash (304B) \cite{xu2026deepseek}, GLM-5.2 (753B) \cite{zeng2026glm}, gpt-oss-120B (oss in figures) \cite{agarwal2025gpt}, and Qwen3.6-35B \cite{team2025qwen3}, serve as open source reasoning models. Mistral-Small-3.2-24B \cite{liu2026ministral} and Apertus-v1.5-70B \cite{hernandez2026apertus} serve as open source non-reasoning model baselines. Claude Opus 5 \cite{anthropic2026claudeopus5}, GPT 5.6 Sol \cite{openai2026gpt56solpro}, and Gemini 3.1 Pro \cite{gemini31pro}, all act as reasoning closed-source frontier models.

In order to evaluate whether the KCP usage has an advantage over the model simply having access to the required information, we evaluate each of the models above on closed-book answering \cite{brown2020language}, RAG \cite{lewis2020retrieval}, and KCP cartridge usage. The documents for the RAG baseline are constructed by building text documents from the ABox and TBox of the ontologies that contain the labels, synonyms, SMILES, relationships, functional groups, mechanisms, SMIRKS, and parent classes. Section \ref{appendix} contains more information on our implementation of the RAG pipeline.

We evaluate the chosen models on their use of the KCP on the benchmarking datasets: AcidBase, RxClass (one, two, and three hops) totaling 440 questions across the four datasets. The models are evaluated on their ability to answer questions using no tools (closed book), RAG, and KCP. Each configuration is executed three times, at temperature $T=0,0.01,0.1$, totaling 23,760 individual tasks for open source models. We report the across-run mean with 95\% confidence interval as the error bar. We report QA accuracy, and a smaller analysis of reasoning and grounding for tool usage.

\section{Results and Discussion} \label{results}

\begin{figure}[h!]
    \centering
    \includegraphics[width=1\linewidth]{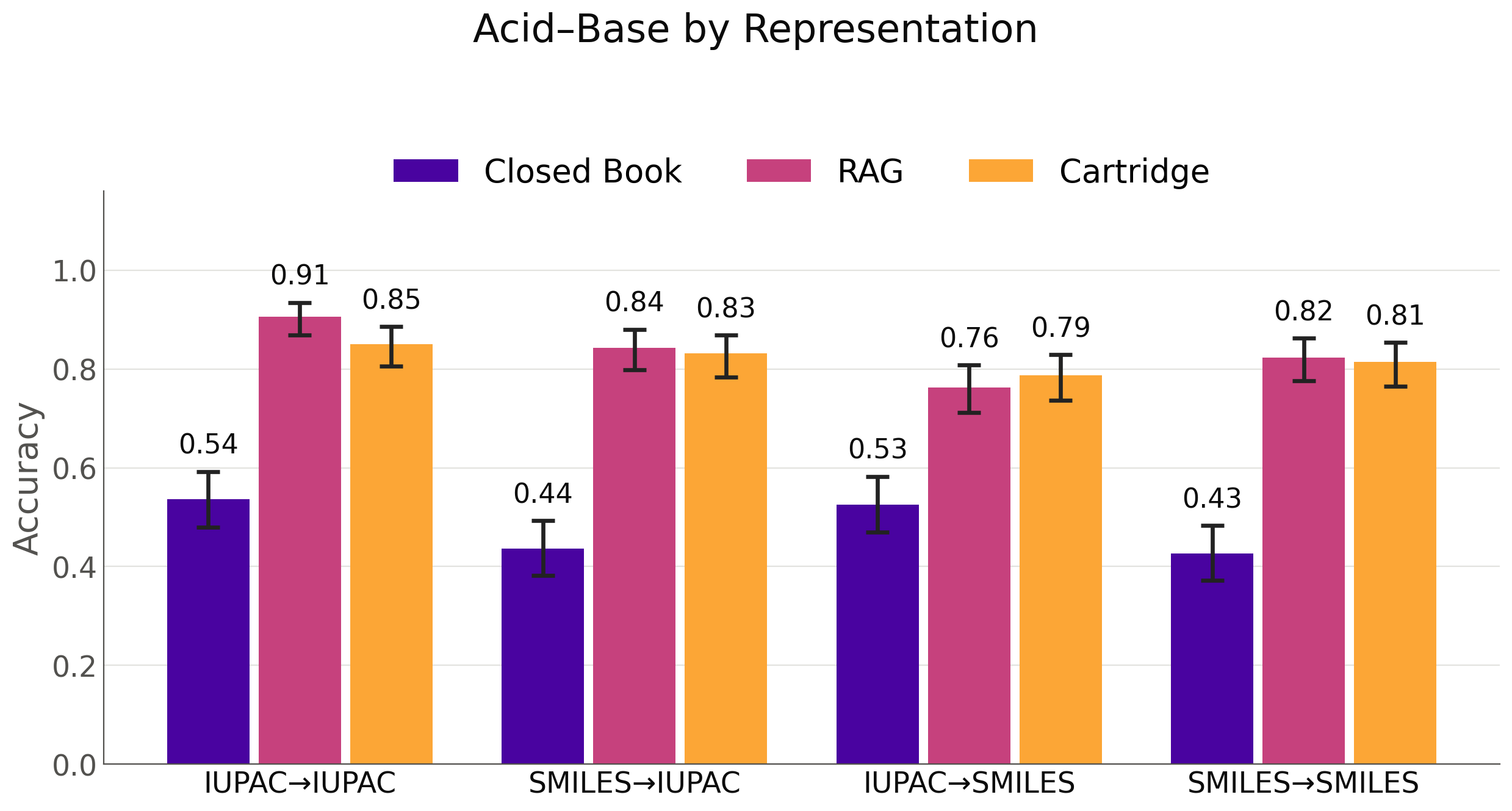}
    \caption{\textbf{Acid--base accuracy split by question and answer modality.}
    RAG and the cartridge perform comparably on representation conversion (IUPAC$\leftrightarrow$SMILES), where the answer is a single lookup rather than a traversal.}
    \label{fig:AcidBaseConversion}
\end{figure}

\textbf{Acid-Base Performance:} For Acid-Base chemistry questions (Figure \ref{fig:AcidBaseQA}), the use of the cartridge allows reasoning open-source models to obtain a higher average accuracy, exceeding both closed book and RAG. The open source non-reasoning models (Mistral and Apertus) fail to utilize the information in the cartridge better than RAG. This indicates that the usefulness of the cartridge is dependent on the capabilities of the base model itself. However, when conversion modalities are tested (when the question is given in one format and the model is asked to give an answer in another), as shown in Figure \ref{fig:AcidBaseConversion} in section \ref{appendix}, the similar performance of RAG and the cartridge indicates that the LLM only requires the information in the ontology to convert between IUPAC and SMILES, and that structured interaction is not entirely necessary in this case. 

\begin{figure}[ht]
    \centering
    \includegraphics[width=0.80\linewidth]{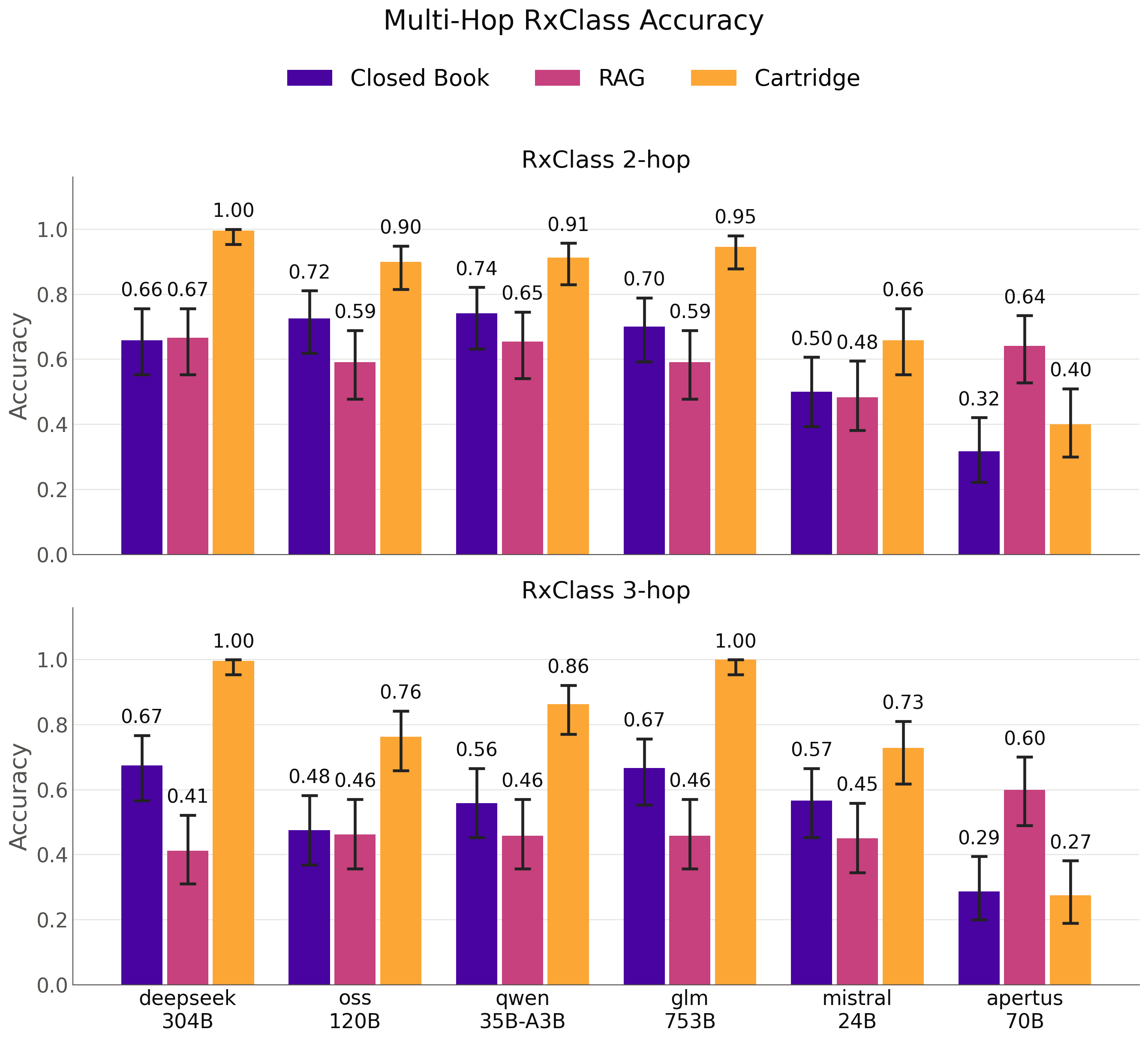}
    \caption{\textbf{Multi hop reaction questions exaggerate RAG difficulty.} KCP reproduces its advantage over RAG and closed book responses. The large reaction ontology and multi-hop questions require principled navigation of the graph to answer questions. Error bars are 95\% confidence intervals.}
    \label{fig:rxclassmultihop}
\end{figure}

\textbf{Reaction QA:} For the single-hop reaction classification QA, the cartridge provides an advantage over both RAG and closed book experiments. The exception is RAG in the case of Apertus (Figure \ref{fig:RxClass1hop}). We attribute this to the complicated nature of reaction classification, with which LLMs have historically struggled \cite{schwaller2021mapping,mirza2025framework}. The model in this case is required to have both a structural and categorical understanding of organic reactions \cite{probst2022reaction}. 

Multi-hop QA over the reaction classification questions exaggerated the advantage of the cartridge over RAG (Figure \ref{fig:rxclassmultihop}). In this case, the RAG performance dropped when compared to the closed book experiments. While the RAG provides the appropriate information to answer the questions, the multi-hop reasoning requires linking the information in a way that the native LLM is perhaps unsuited for. This shows clear advantage of the cartridge in cases when the ontology must be navigated.  As in the other experiments, Apertus is an exception to this trend. 

\begin{figure}[ht]
    \centering
    \includegraphics[width=0.9\linewidth]{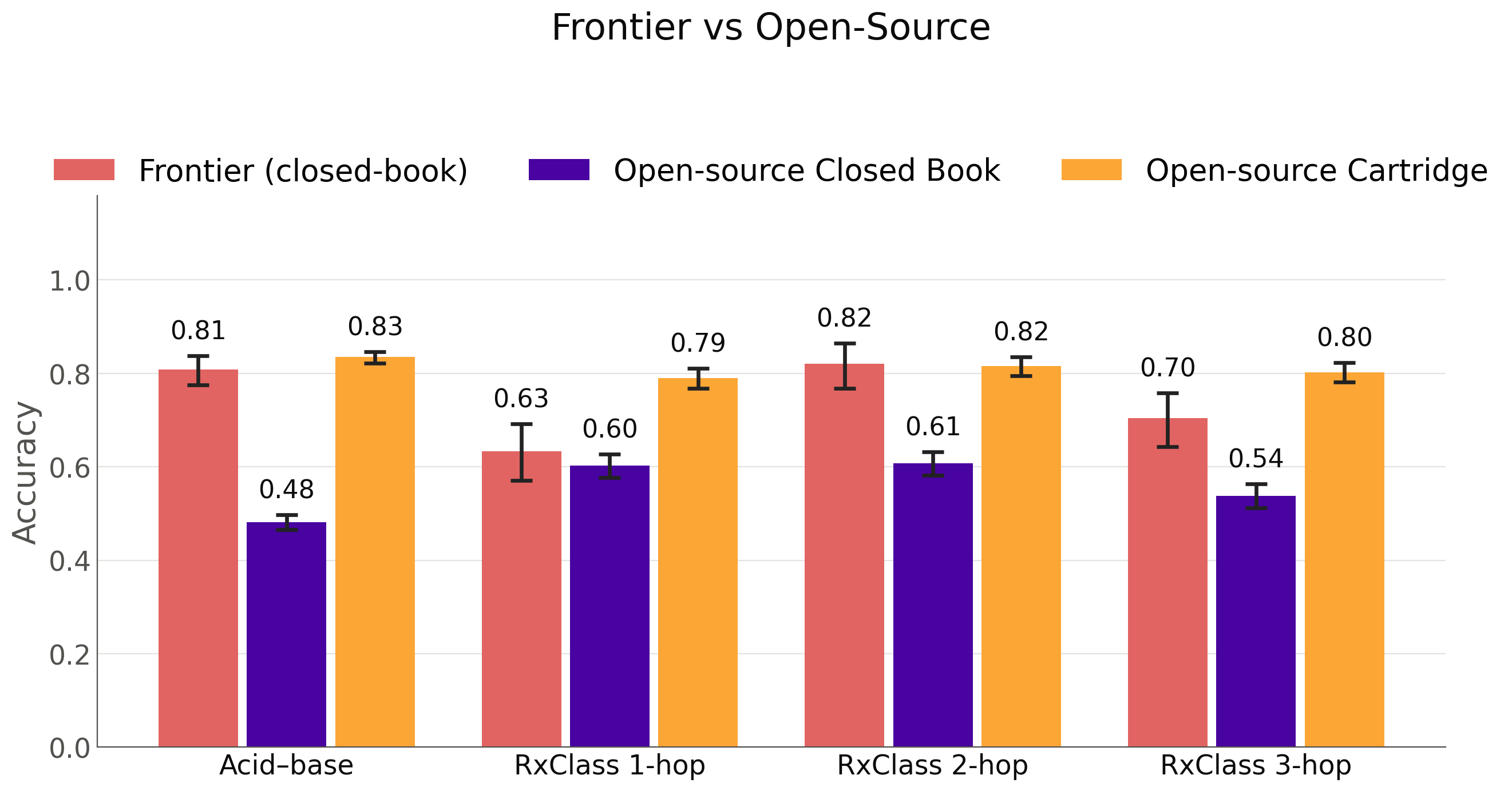}
    \caption{\textbf{When averaged across runs, KCP cartridges close the gap between out-of-the-box frontier models and open source models.}}
    \label{fig:FrontierVCartridge}
\end{figure}

\begin{figure}[h!]
    \centering
    \includegraphics[width=1\linewidth]{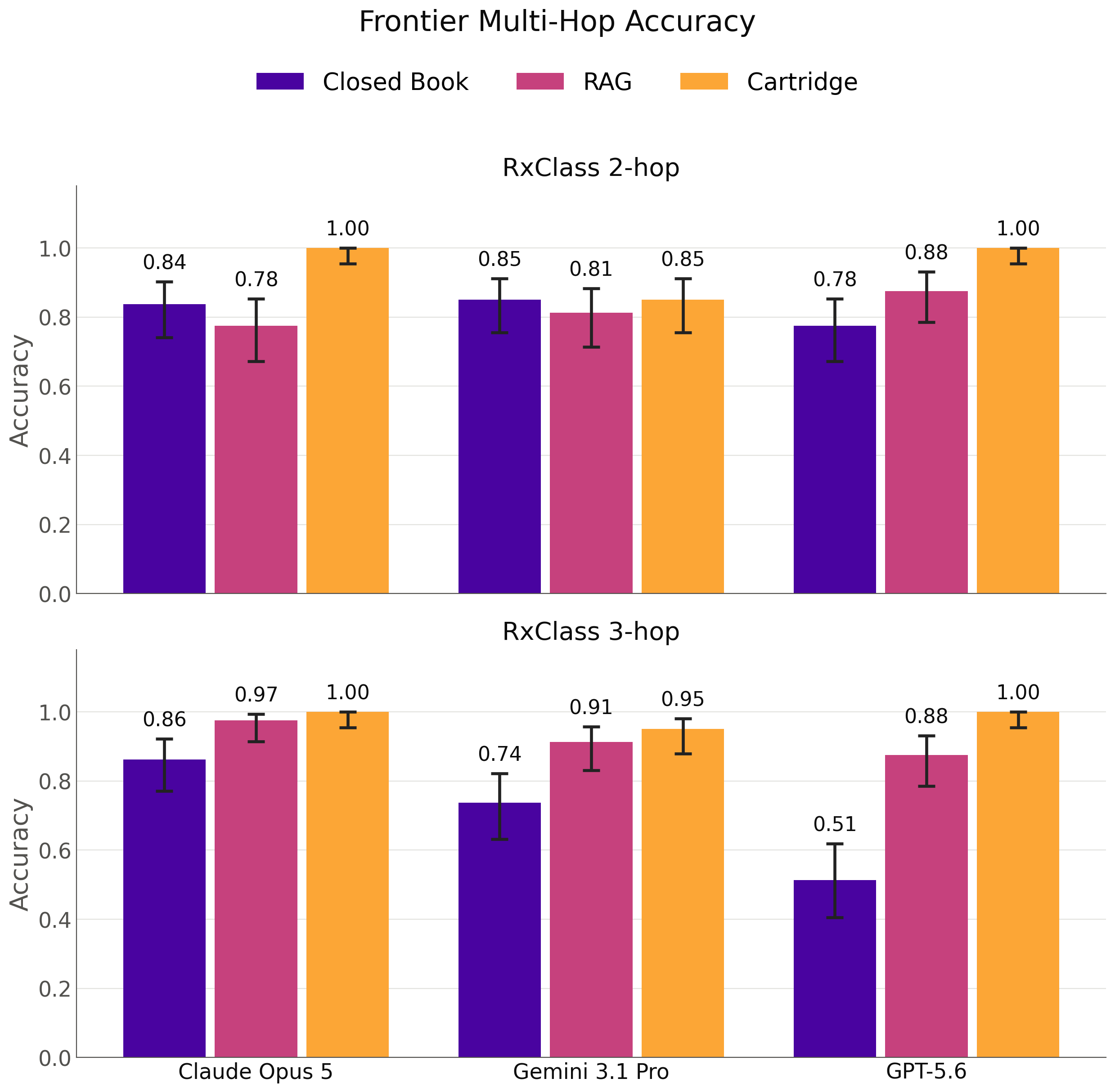}
    \caption{\textbf{Frontier models by arm across all benchmarks.} Cartridge access improves frontier accuracy as well, indicating the effect is not confined to models with weaker parametric knowledge.}
    \label{fig:MultihopFrontiers}
\end{figure}

\textbf{Closed Source Frontier Models vs Open source Models:} A central motivation for KCP was to let open-weight models close the domain-knowledge gap that separates them from frontier systems. Comparing closed-book frontier performance against open-weight models (Figure~\ref{fig:FrontierVCartridge}) with a cartridge shows that this gap largely disappears when averaged across benchmarks. Cartridge open models are competitive with closed-book frontier models, suggesting that reliable tool use can compete with baked-in knowledge. Exposure to the cartridge also improved the overall performance of the frontier language models, as shown in Figure~\ref{fig:MultihopFrontiers}.
\begin{figure}[hb]
    \centering
    \includegraphics[width=1\linewidth]{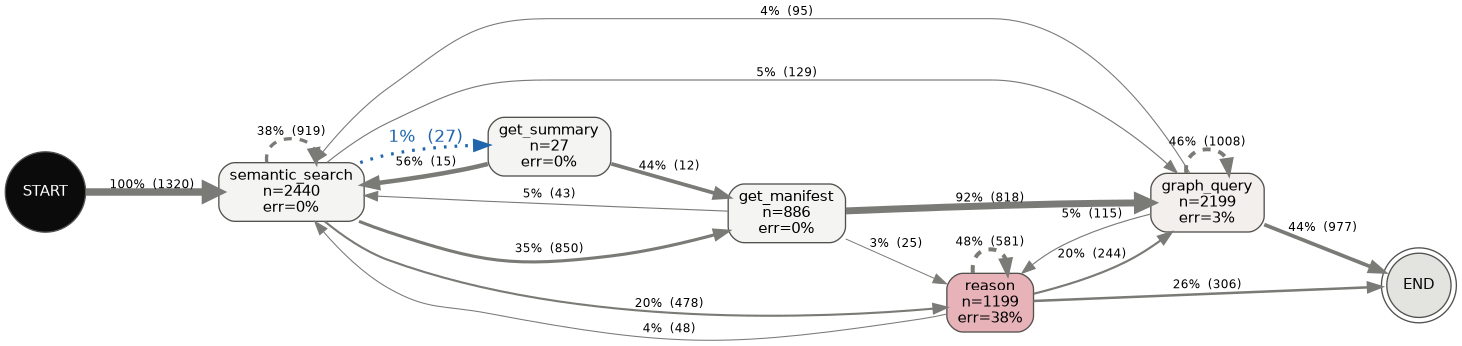}
    \caption{\textbf{Analysis of Agent behavior reveals tool use patterns.}}
    \label{fig:GLMTools}
\end{figure}

\textbf{Tool-Use Analysis: }Because every tool call is logged, we can analyze how the cartridge is used, and whether correct answers are actually derived from the graph, an example of which can be found in Figure~\ref{fig:GLMTools}. Models overwhelmingly ground their answers via SPARQL: the \texttt{graph\textunderscore query} tool is invoked on 63--97\% of cartridge items, and the explicit \texttt{reason} tool on 25--44\%, except Apertus, which invokes reasoning on just 1\% of items. 95.3\% of correct multi-hop answers have a tool trace that touched a gold witness IRI on the required reasoning path, and accuracy is 0.842 when the trace reaches the witness versus only 0.453 when it does not. This means the QA outcome is at least correlated with the reasoning behavior that the cartridge enables.
\section{Conclusion} \label{discussion}
We introduced the Knowledge-Context Protocol, an MCP-based format that packages an ontology as a callable cartridge, together with automated benchmark construction from the axioms of the ontologies. Evaluating models across 440 questions in acid-base and reaction chemistry, we found that structured access increased question answering capabilities. Logged tool calls showed that correct answers were predominantly those whose traces reached the required witness IRIs, suggesting that the gain comes from navigating the ontologies. The approach depends on the base model, as non-reasoning baselines gained little to no performance increase compared to RAG, but above that threshold, cartridge-equipped open-weight models are competitive with closed-book frontier models. Since any conforming ontology can be loaded without task-specific engineering, extending KCP beyond chemistry may open avenues towards integration of open source LLMs with domain specific grounding without relying on external providers.

\section{Code Availability}

All code and data used in the construction of this study can be found at \url{https://github.com/schwallergroup/KCP}.

\bibliographystyle{unsrtnat}
\bibliography{References}

\section{Appendix} \label{appendix}

\subsection{KCP Architecture and Tool Suite}

\begin{figure}[ht]
    \centering
    \includegraphics[width=1\linewidth]{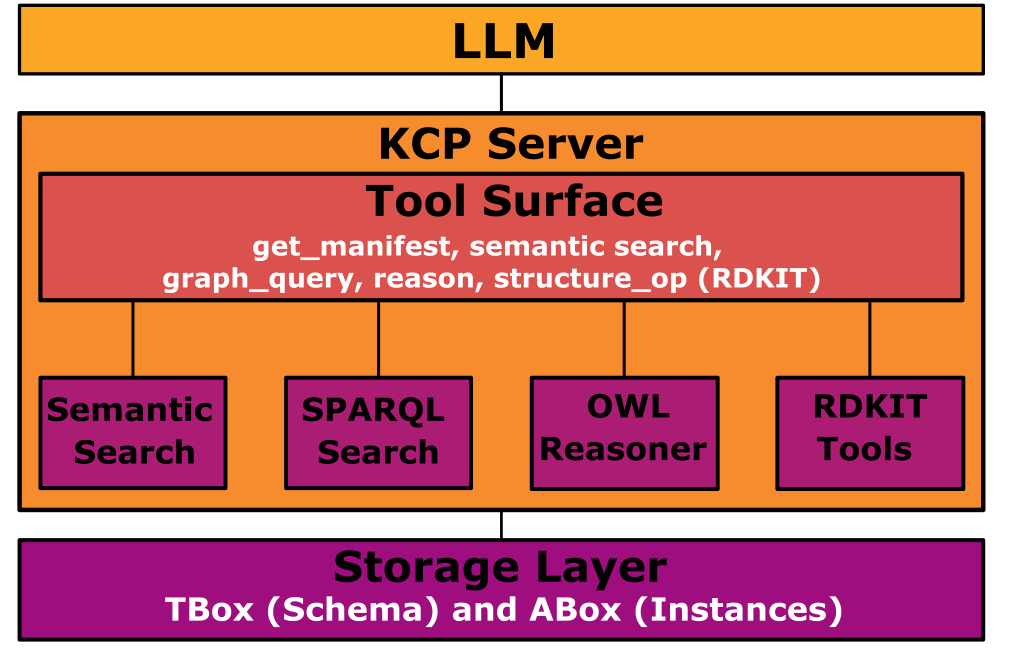}
    \caption{\textbf{KCP architecture.} A cartridge is built offline from a source
    ontology, validated, and loaded at run time into an in-memory quad store
    exposed to the model through an MCP tool interface.}
    \label{fig:KCPArch}
\end{figure}

The LLMs integrate with cartridges through six tools with standardized
function-calling schemas served over MCP (Table \ref{tab:tools}). For evaluation
we drive these tools through an in-process dispatcher that mirrors the MCP server
and runs deterministically inside the harness. The agent answers by emitting a
JSON object containing both the final answer and the IRIs \cite{duerst2005rfc} it relied on,
which is what makes the grounding analysis in Section \ref{results} possible.

\begin{table}[h]
\centering
\caption{Tools exposed by the KCP server.}
\label{tab:tools}
\begin{tabular}{ll}
\toprule
Tool & Function \\
\midrule
\texttt{get\textunderscore manifest}    & Namespaces, declared vocabulary, reasoning profile \\
\texttt{get\textunderscore summary}     & Size, top-level classes, available relations \\
\texttt{semantic\textunderscore search} & Ranked entity retrieval by label or synonym \\
\texttt{graph\textunderscore query}     & SPARQL queries over the loaded quad store \\
\texttt{structure\textunderscore op}    & RDKit  operations on chemical structures \\
\texttt{reason}           & OWL  consistency, subsumption, witness chains \\
\bottomrule
\end{tabular}
\end{table}

\subsection{Cartridge Construction}

A cartridge is a directory containing a manifest, a TBox, and an ABox. The
builder computes a seed closure over the source ontology: starting from a set of
seed IRIs, it retains all axioms reachable within the declared vocabulary,
yielding a self-contained subgraph that entails the same facts over the seeds as
the full ontology. Chemical literals are parsed and canonicalized with RDKit
\cite{rdkit} so that SMILES from different sources normalize to a single form, and the
result is checked for OWL consistency before the cartridge is written. Builds
that fail validation are rejected rather than repaired, so a loaded cartridge is
guaranteed parseable and consistent.

\subsection{QA Benchmark Construction}

We model each cartridge as an RDF knowledge graph $G=(V,E)$ whose vertices $V$
are IRIs (classes and entities) and whose labeled edges
$E\subseteq V\times P\times V$ are typed relations $p\in P$. The TBox induces a
partial order $\sqsubseteq$ on classes via \texttt{rdfs:subClassOf}, and OWL
entailment lets us ask whether $\mathcal{T}\models A\sqsubseteq B$ (subsumption).
A $k$-hop question is one whose answer requires a relational path

$$e_0 \xrightarrow{p_1} e_1 \xrightarrow{p_2} \cdots \xrightarrow{p_k} e_k,$$

where the sought answer is $e_k$; single-hop factual lookup is the case $k=1$.
Questions are generated by enumerating paths of the required length, discarding
those whose endpoints are not uniquely determined, and instantiating a natural
language template per relation type. Each item retains the full path as a set of
\emph{gold witness IRIs} $\{e_0,\dots,e_k\}$, which serves both as the answer key
and as the reference used in the tool-trace analysis. Templates contain no
reference to the ontology, KCP, or IRIs, so an item is answerable by any model
with the relevant chemical knowledge. The benchmark comprises 200 acid--base
items and 240 reaction items, 80 at each of $k=1,2,3$.

\subsection{RAG Implementation}

Documents are ranked against the question with Okapi BM25 \cite{robertson2009probabilistic} (parameters
$k_1=1.5$, $b=0.75$), and the top-5 retrievals are stuffed into the prompt as
context, with the model instructed to answer only from that context. The BM25
score of any retrieval $d$ for query $q$ is:
$$\mathrm{BM25}(q,d)=\sum_{t\in q}\mathrm{IDF}(t)\,\frac{f(t,d)\,(k_1+1)}{f(t,d)+k_1\!\left(1-b+b\,\frac{|d|}{\mathrm{avgdl}}\right)},$$
with $f(t,d)$ the term frequency, $|d|$ the document length, and
$\mathrm{avgdl}$ the mean document length. One document is emitted per entity or
class, containing its labels, synonyms, SMILES, relations, functional groups,
mechanisms, SMIRKS, and parent classes, so the corpus is information-equivalent
to the cartridge and differs only in being unstructured and retrieved by lexical
similarity.

\subsection{Answer Grading}

All arms emit answers in the same JSON schema and are graded identically. A
response is correct if its answer field matches the gold entity after
normalization: case folding and whitespace stripping for labels, matching against
the full synonym set of the gold entity, and canonicalization through RDKit for
SMILES so that equivalent structures written differently are not penalized.
Subsumption items are graded on the boolean verdict. Grading is exact-match
after normalization, with no model-based judging, so scores are reproducible from
the released traces. Malformed or absent answers are scored incorrect.

\subsection{Additional Results }

\begin{figure}[h!]
    \centering
    \includegraphics[width=1\linewidth]{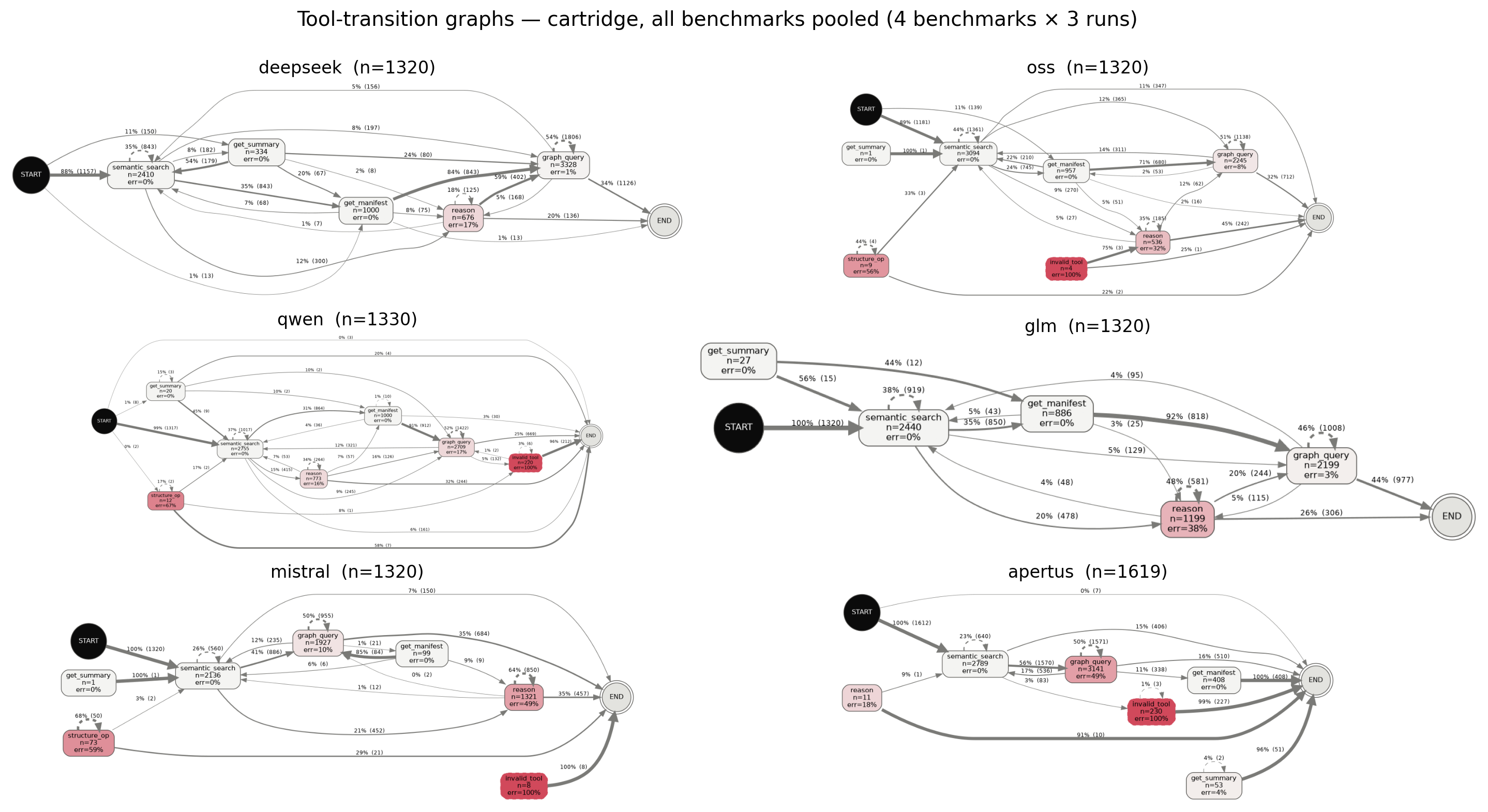}
    \caption{\textbf{Tool-transition patterns for all open-weight models.} Reasoning models converge on search-then-query-then-reason sequences, while Apertus rarely invokes \texttt{reason}.}
    \label{fig:AllTools}
\end{figure}

\end{document}